\documentclass{article}
\usepackage[numbers]{natbib}
\PassOptionsToPackage{dvipsnames}{xcolor}
\usepackage[preprint]{neurips_2025_custom}
\AtBeginDocument{\setlength{\headheight}{14.4pt}\addtolength{\topmargin}{-2.4pt}}
\usepackage{amsmath,amsfonts,bm}

\def\eqref#1{equation~\ref{#1}}

\def\1{\bm{1}}

\DeclareMathAlphabet{\mathsfit}{\encodingdefault}{\sfdefault}{m}{sl}
\SetMathAlphabet{\mathsfit}{bold}{\encodingdefault}{\sfdefault}{bx}{n}

\DeclareMathOperator*{\argmax}{arg\,max}

\usepackage[utf8]{inputenc}
\usepackage[T1]{fontenc}
\usepackage{xcolor}
\usepackage{subcaption}
\definecolor{linkColor}{rgb}{0.14,0.34,0.62}
\usepackage[colorlinks=true,linkcolor=linkColor,citecolor=linkColor,filecolor=linkColor,urlcolor=linkColor]{hyperref}
\usepackage{url}
\usepackage{booktabs}
\usepackage{amsfonts}
\usepackage{amsmath}
\usepackage{amssymb}
\usepackage{amsthm}
\usepackage{mathtools}
\renewcommand{\eqref}[1]{(\ref{#1})}
\usepackage{nicefrac}
\usepackage{microtype}
\usepackage{graphicx}
\usepackage{multirow}
\usepackage{multicol}
\usepackage{algorithm}
\usepackage{algorithmic}
\usepackage{listings}
\usepackage{enumitem}
\usepackage{colortbl}
\usepackage{array}
\usepackage{pifont}
\usepackage{xspace}
\usepackage{bm}
\usepackage{makecell}

\definecolor{keywordcolor}{RGB}{11,94,215}
\definecolor{stringcolor}{RGB}{163,21,21}
\definecolor{commentcolor}{RGB}{15,118,110}
\definecolor{npohl}{RGB}{232,242,255}
\definecolor{npokey}{RGB}{12,74,176}
\definecolor{gray0}{rgb}{0.89,0.94,1.0}
\definecolor{gray1}{rgb}{0.95,0.97,0.99}

\newcommand{\Ours}{\textup{NPO}\xspace}
\newcommand{\norecomp}{\hyperlink{fn:norecomp}{$^\dagger$}\xspace}

\title{Nesterov Policy Optimization}

\author{%
\textbf{Yuzhong Zhao}\thanks{Equal contribution.}\quad \textbf{Lingjie Jiang}\footnotemark[1]\quad \textbf{Yilin Jia}\quad \textbf{Xun Wu}\quad \textbf{Daixuan Cheng} \\[2pt]
\textbf{Tengchao Lv}\quad \textbf{Zhiliang Peng}\quad \textbf{Shaohan Huang}\quad \textbf{Li Dong}\quad \textbf{Lei Cui}\quad \textbf{Furu Wei} \\[2pt]
\textnormal{Microsoft Research} \\
\href{https://aka.ms/GeneralAI}{\textnormal{https://aka.ms/GeneralAI}}%
}

\begin{document}

\maketitle
\setcounter{footnote}{0}

\begin{abstract}
Reinforcement learning (RL) with verifiable rewards substantially improves the reasoning ability of large language models (LLMs), yet realistic off-policy training---characterized by asynchronous rollouts, policy staleness, and training--inference mismatch---exposes a sharp trade-off between advancing \emph{task-specific capability} and preserving \emph{general capability} (measured by perplexity on general pre-training text).
In this regime, widely used algorithms such as GRPO and Score Centering variants suffer severe instability: task accuracy collapses while general-text perplexity drifts substantially.
To maximize task-specific gains while keeping general capability intact, we propose \textit{\textbf{N}esterov \textbf{P}olicy \textbf{O}ptimization} (\textbf{\Ours}), an off-policy RL algorithm derived from Policy Mirror Descent with a Nesterov-updated anchor policy.
This anchor uses slow parameter averaging to damp short-term drift and lookahead to track the current policy. By regularizing updates toward this moving anchor, our ratio-free mirror-descent objective stabilizes learning from stale, mismatched rollouts.
Across reasoning and multi-environment agentic RL benchmarks under FP4 asynchronous training, \Ours prevents collapse, substantially improves task accuracy over strong off-policy baselines, and keeps general-text perplexity close to the base model, offering a simple, principled path to high-reward, low-forgetting LLM RL in realistic off-policy settings. Code is available at \url{https://github.com/callsys/NPO}.
\end{abstract}

\begin{figure*}[!htbp]
    \centering
    \includegraphics[width=1.0\linewidth]{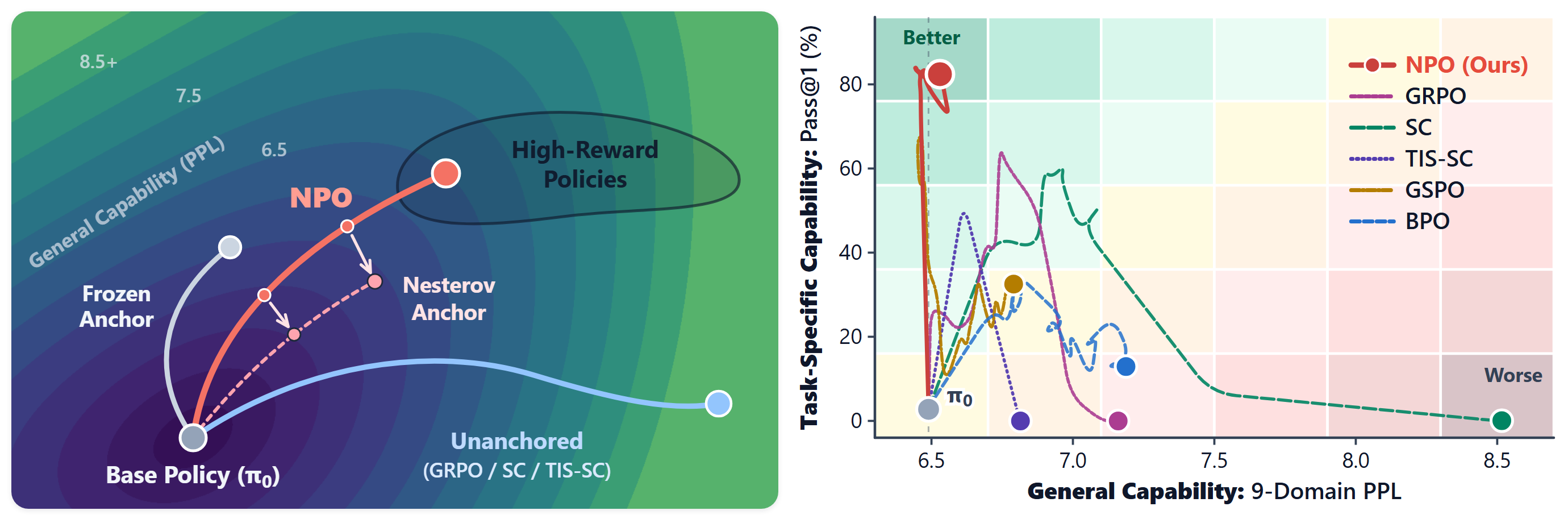}
    \caption{\textbf{Advancing task-specific capability without forgetting.}
    \textbf{Left:} Unanchored RL drifts into high-perplexity regions and misses the high-reward optimum, while a frozen anchor limits task progress. \Ours tethers updates to a moving Nesterov anchor to suppress spurious drift while reaching high-reward policies close to $\pi_0$.
    \textbf{Right:} Training trajectories on Countdown (smoothed for clarity). \Ours climbs to high Pass@1 while staying close to base-model perplexity. In contrast, every baseline peaks early and drifts toward higher perplexity: GSPO and BPO lose most of their gains, while SC, GRPO, and TIS-SC collapse to near-zero accuracy.}
    \label{fig:1}
\end{figure*}
\section{Introduction}
\label{sec:intro}

Reinforcement learning with verifiable rewards (RLVR) is a cornerstone of post-training large language models (LLMs)~\citep{shao2024deepseekmath,deepseekr1}.
In realistic deployments, however, LLM RL is inherently off-policy.
Asynchronous actor--learner pipelines~\citep{espeholt2018impala,sheng2025hybridflow} decouple rollout generation from training, so rollouts come from policies several updates old (policy staleness), while differences between the inference and training stacks introduce training--inference mismatch.
These shifts inject correlated noise into every gradient step, pushing the policy away from the base model $\pi_0$.
An effective RL algorithm must therefore balance a sharp trade-off: improving \emph{task-specific capability}, measured by accuracy on verifiable-reasoning and agentic tasks, while preserving \emph{general capability}, measured by general-text perplexity relative to $\pi_0$~\citep{shenfeld2026razor,jin2026heals,luo2026rlforgets}.

Existing policy optimization methods fail to resolve this trade-off for two fundamental reasons (Figure~\ref{fig:1}).
First, most existing algorithms are designed from an on-policy perspective and are inherently ill-suited to realistic off-policy settings.
Standard policy-gradient methods such as PPO~\citep{schulman2017proximal} and GRPO~\citep{shao2024deepseekmath} rely on importance-sampling (IS) ratios whose variance is inflated by policy staleness and training--inference mismatch, destabilizing updates and triggering policy collapse alongside severe forgetting.
Recent methods alleviate single-step instability by refining clipping or aggregating importance ratios across tokens~\citep{yu2025dapo,zhao2025gmpo,zheng2025gspo}, or by centering token scores under the behavior policy, as in Score Centering (SC) and its importance-weighted variant TIS-SC~\citep{scorecentering2026}.
Second, even when individual updates are stabilized, existing methods lack an effective \emph{anchor}---a reference policy toward which updates are regularized---to control long-horizon drift.
Without a persistent anchor, off-policy noise accumulates over training: on Countdown, GRPO, SC, and TIS-SC collapse, while GSPO and BPO lose accuracy as general-text perplexity rises (Figure~\ref{fig:1}, right).
Yet simply freezing the anchor at $\pi_0$ fails in the opposite direction: while it preserves \emph{general capability}, it continually pulls the policy back toward the initial model and caps \emph{task-specific capability} well short of high-reward solutions (Figure~\ref{fig:1}, left).

Motivated by both failure modes, we propose \textit{\textbf{N}esterov \textbf{P}olicy \textbf{O}ptimization} (\textbf{\Ours}), an off-policy RL algorithm derived from Policy Mirror Descent (PMD)~\citep{lan2023policy} with a Nesterov-updated anchor policy.
\Ours resolves the capability--forgetting trade-off through two complementary mechanisms.
First, to learn stably from stale and mismatched rollouts, \Ours replaces fragile importance-sampling ratios with a mirror-descent objective that pairs reward maximization with an analytical trust-region penalty toward an anchor policy.
Second, rather than freezing this anchor at $\pi_0$, \Ours tethers updates to a continuously moving anchor policy that tracks the optimization trajectory via Nesterov momentum.
Intuitively, this moving anchor acts as a long-horizon filter: it averages out high-frequency off-policy noise and suppresses spurious parameter drift, while advancing along consistent high-reward directions without capping task performance.
Lookahead keeps the anchor close to the current policy, moderating the pullback toward older parameters without shortening the anchor's long-horizon memory.
Together, these two mechanisms produce selective, minimal-drift updates that advance \emph{task-specific capability} while keeping \emph{general capability} close to $\pi_0$, avoiding both the late-stage collapse of unanchored RL and the accuracy ceiling of a frozen reference (Figure~\ref{fig:1}).

Our main contributions are three-fold:
\begin{itemize}[leftmargin=*,itemsep=4pt,topsep=5pt]
    \item \textbf{Problem diagnosis:} We empirically characterize the sharp trade-off between \emph{task-specific capability} and \emph{general capability} in realistic off-policy LLM RL (asynchronous rollouts, policy staleness, and training--inference mismatch), showing why unanchored methods collapse or drift while overly tight anchors limit task progress.
    \item \textbf{Algorithm and analysis (Section~\ref{sec:method}):} We propose \textbf{\Ours}, which combines a Policy Mirror Descent objective with a Nesterov-updated anchor policy. We show that the slow average sets the direction of the pull toward the anchor while lookahead sets its strength, so the anchor can stay close to the current policy without shortening its memory.
    \item \textbf{Empirical validation (Section~\ref{sec:experiment}):} On Qwen3.6-35B-A3B with asynchronous FP4-quantized rollouts, \Ours outperforms compute-matched baselines (GRPO, GSPO, SC, TIS-SC, and BPO) on Countdown, AIME 2024--2026, and multi-environment agentic RL (ALFWorld, Sokoban, and WebShop), while keeping general-text perplexity close to that of the base model. In contrast, baselines either trade \emph{general capability} for accuracy or fall far behind, and all of them collapse or degrade as training continues.
\end{itemize}

\section{Related Work}
\label{sec:relate_work}

\noindent\textbf{Policy-Gradient RL for LLMs and Off-Policy Fragility.}
PPO~\citep{schulman2017proximal} and GRPO~\citep{shao2024deepseekmath,deepseekr1} are the standard policy-gradient methods for RLVR, with recent variants refining token/sequence ratio clipping, advantage bias, and entropy stability~\citep{yu2025dapo,drgrpo,zhao2025gmpo,zheng2025gspo,sapo2025,cui2025entropy_mechanism}, as well as multi-turn agentic credit assignment~\citep{feng2025gigpo}.
Because these methods assume near-on-policy rollouts and rely on importance ratios between the current and behavior policies, they become fragile in asynchronous actor--learner systems~\citep{espeholt2018impala,sheng2025hybridflow}, where policy staleness and quantization-induced training--inference mismatch push importance ratios far from unity and clipping alone fails to prevent collapse.

\noindent\textbf{Score Centering and Policy Mirror Descent.}
Score Centering (SC)~\citep{scorecentering2026} corrects training--inference mismatch without requiring importance ratios by centering token scores under the behavior policy $\mu$, and can optionally be combined with truncated importance ratios (TIS-SC); however, it introduces no anchor to bound policy drift across updates.
Policy Mirror Descent (PMD)~\citep{tomar2022mdpo,lan2023policy} instead regularizes each update toward a reference policy via KL divergence, and regression-style objectives that avoid computing the policy normalizer---including DPO~\citep{rafailov2023dpo}, Trajectory Balance (TB)~\citep{malkin2022trajectory} and its asynchronous variant TBA~\citep{bartoldson2025tba}, and BPO~\citep{bpo2026}---make mirror-descent updates trainable directly on off-policy samples.
By minimizing the residual variance of the PMD optimality condition under $\mu$, \Ours naturally yields a ratio-free objective that recovers SC's behavior-centered score alongside an analytical penalty toward a Nesterov anchor (Section~\ref{sec:method}).

\noindent\textbf{Reference Policies, Moving Anchors, and Forgetting.}
The choice of reference policy governs the trade-off between task-specific gains and the forgetting of general capability~\citep{shenfeld2026razor,luo2026rlforgets}.
Keeping the anchor fixed at $\pi_0$ throughout training protects general capability but limits task-specific gains; conversely, anchoring only to the previous iterate $\pi_{\theta_k}$ (standard PMD) constrains a single step with no multi-step memory, allowing drift to accumulate.
Moving-reference approaches~\citep{gorbatovski2024trdpo,rame2024warp,zhang2026emapg} sit between these extremes by replacing the static anchor with a moving average of past policies---for instance, EMA-PG~\citep{zhang2026emapg} pairs an exponential moving average (EMA) anchor with a top-$k$ KL estimator inside GRPO.
Building on this paradigm and inspired by Nesterov acceleration~\citep{nesterov1983method} and Polyak averaging~\citep{polyak1992acceleration}, \Ours incorporates lookahead into the moving reference policy within a PMD objective, allowing the anchor geometry itself to govern both long-horizon memory and pullback proximity. An extended discussion of related work is provided in Appendix~\ref{app:related_work}.
\section{Nesterov Policy Optimization}
\label{sec:method}

\textbf{\Ours} pairs a Policy Mirror Descent (PMD) update against an anchor policy $\pi_{\phi_k}$ with a Nesterov moving-anchor update for $\phi_k$.
We first present the core formulation (Section~\ref{sec:overview}), then derive a tractable training objective (Section~\ref{sec:derivation}), and finally analyze the gradient structure and moving-anchor behavior of \Ours (Section~\ref{sec:theory}).

\subsection{Formulation Overview}
\label{sec:overview}

We optimize an autoregressive policy $\pi_\theta(a \mid s)$, initialized from a base model $\pi_0 := \pi_{\theta_0}$, where state $s$ is the context prefix and action $a$ is the next token from vocabulary $\mathcal{V}$.
In asynchronous RL, rollout workers sample from stale policy versions or a different inference stack, so each rollout token $(s,a)$ comes from a behavior policy $\mu$ whose distribution $\mu(\cdot \mid s)$ can differ from $\pi_\theta(\cdot \mid s)$ and vary across a batch.
Let $A^{\mu}(s,a)$ denote the token-level advantage under $\mu$, satisfying $\mathbb{E}_{a\sim\mu(\cdot\mid s)}[A^{\mu}(s,a)] = 0$.

At step $k$, \Ours maintains learner parameters $\theta_k$, their slow moving average $m_k$, and an anchor policy $\pi_{\phi_k}$, initialized at $m_0 = \phi_0 = \theta_0$.
Each step performs a Policy Mirror Descent~\citep{lan2023policy} update that favors high-advantage tokens while penalizing divergence from the anchor:
\begin{equation}
\theta_{k+1} = \argmax_{\theta}\; \mathbb{E}_{s\sim\mu}\Big[ \mathbb{E}_{a \sim \pi_\theta(\cdot\mid s)}\big[A^{\mu}(s,a)\big] - D_{\mathrm{KL}}\big(\pi_\theta(\cdot\mid s) \,\Vert\, \pi_{\phi_k}(\cdot\mid s)\big) \Big], \label{eq:pmd_subproblem}
\end{equation}
where $s\sim\mu$ denotes states visited by the rollouts.
The anchor is then updated from $\theta_{k+1}$:
\begin{equation}
m_{k+1} = \beta\, m_k + (1 - \beta)\,\theta_{k+1}, \qquad
\phi_{k+1} = \alpha\,\theta_{k+1} + (1 - \alpha)\,m_{k+1}, \label{eq:nesterov_anchor}
\end{equation}
where $\beta \in [0, 1)$ is the memory decay and $\alpha \in [0, 1)$ is the lookahead weight.
Unlike a frozen anchor $\pi_0$, which tethers the learner to the base model and caps task progress, the slow average $m_k$ tracks the learner over a horizon controlled by $\beta$, smoothing short-term drift.
By interpolating the anchor between $m_k$ and $\theta_k$, $\alpha$ directly controls the strength of the KL pullback: larger $\alpha$ moves $\phi_k$ closer to $\theta_k$ and weakens the pull toward older parameters (Section~\ref{sec:theory}).

Because the inner expectation in Eq.~\eqref{eq:pmd_subproblem} requires advantages for every token in $\mathcal{V}$ whereas a rollout observes only the sampled token, we next derive a tractable loss that relies solely on sampled rollouts.

\subsection{Practical Training Objective}
\label{sec:derivation}

For a fixed behavior policy $\mu$, the objective in Eq.~\eqref{eq:pmd_subproblem} decouples across states and is strictly concave over action distributions.
Fix a visited state $s$.
Assuming its maximizer is realizable by $\pi_\theta$, the optimal update satisfies
\begin{align*}
\pi_{\theta_{k+1}}(a\mid s) = \frac{\pi_{\phi_k}(a\mid s)\exp(A^{\mu}(s,a))}{Z_k(s)},
\qquad
Z_k(s) = \sum_{v\in\mathcal{V}}\pi_{\phi_k}(v\mid s)\exp(A^{\mu}(s,v)),
\end{align*}
where $Z_k(s)$ is an intractable normalizing constant.
Taking logarithms gives
\begin{align*}
\log\frac{\pi_{\theta_{k+1}}(a\mid s)}{\pi_{\phi_k}(a\mid s)} - A^{\mu}(s,a) = -\log Z_k(s).
\end{align*}
Crucially, the right-hand side is constant across actions $a$.
Under the behavior distribution $\mu(\cdot\mid s)$, a function of $a$ is constant on its support if and only if its variance is zero.
We therefore fit $\pi_\theta$ by minimizing the residual variance under $\mu(\cdot\mid s)$, which requires no importance ratios $\pi_\theta/\mu$ and attains its minimum of zero at $\pi_{\theta_{k+1}}$ (uniquely when $\mu(\cdot\mid s)$ has full support).

Expanding $\operatorname{Var}(X-Y) = \operatorname{Var}(X) - 2\operatorname{Cov}(X,Y) + \operatorname{Var}(Y)$ immediately separates the reward-dependent term from the policy regularizer:
\begin{align}
\frac{1}{2}\operatorname{Var}_{a\sim\mu(\cdot\mid s)}\!\left(\log\frac{\pi_\theta(a\mid s)}{\pi_{\phi_k}(a\mid s)} - A^{\mu}(s,a)\right)
&= -\operatorname{Cov}_{a\sim\mu(\cdot\mid s)}\!\left(A^{\mu}(s,a),\,\log\frac{\pi_\theta(a\mid s)}{\pi_{\phi_k}(a\mid s)}\right) \notag\\
&\quad + \frac{1}{2}\operatorname{Var}_{a\sim\mu(\cdot\mid s)}\!\left(\log\frac{\pi_\theta(a\mid s)}{\pi_{\phi_k}(a\mid s)}\right) \notag\\
&\quad + \frac{1}{2}\operatorname{Var}_{a\sim\mu(\cdot\mid s)}\!\big(A^{\mu}(s,a)\big),
\label{eq:npo_sq_expand}
\end{align}
where the last term is independent of $\theta$.
The first term aligns the learner's log-ratio with high-advantage tokens, while the second acts as a nonnegative trust-region regularizer toward $\pi_{\phi_k}$, vanishing if and only if $\pi_\theta(\cdot\mid s) \propto \pi_{\phi_k}(\cdot\mid s)$ on $\operatorname{supp}(\mu(\cdot\mid s))$.

To estimate Eq.~\eqref{eq:npo_sq_expand} from rollouts, define the $\mu$-centered log-ratio
\begin{equation}
h_{\theta}(s,a) := \log\frac{\pi_\theta(a\mid s)}{\pi_{\phi_k}(a\mid s)} - \mathbb{E}_{v\sim\mu(\cdot\mid s)}\!\left[\log\frac{\pi_\theta(v\mid s)}{\pi_{\phi_k}(v\mid s)}\right],
\label{eq:npo_centered_ratio}
\end{equation}
which rewrites the two $\theta$-dependent terms in Eq.~\eqref{eq:npo_sq_expand} as
\begin{align*}
\operatorname{Cov}_{a\sim\mu(\cdot\mid s)}\!\left(A^{\mu}(s,a),\,\log\frac{\pi_\theta(a\mid s)}{\pi_{\phi_k}(a\mid s)}\right)
&= \mathbb{E}_{a\sim\mu(\cdot\mid s)}\!\big[A^{\mu}(s,a)\,h_\theta(s,a)\big], \\
\operatorname{Var}_{a\sim\mu(\cdot\mid s)}\!\left(\log\frac{\pi_\theta(a\mid s)}{\pi_{\phi_k}(a\mid s)}\right)
&= \mathbb{E}_{a\sim\mu(\cdot\mid s)}\!\big[h_\theta(s,a)^2\big].
\end{align*}
For each prompt $x$, we draw $G$ rollouts $\{y_i\}_{i=1}^G \sim \mu(\cdot\mid x)$ with undiscounted terminal rewards $\{r_i\}_{i=1}^G$; let $a_{i,t}$ be the $t$-th token of $y_i$, $s_{i,t}$ its preceding context, and $N = \sum_{i=1}^G |y_i|$.
For the first term, since $\mathbb{E}_{a\sim\mu(\cdot\mid s_{i,t})}[h_\theta(s_{i,t},a)] = 0$, the state baseline $V^{\mu}(s_{i,t})$ drops out in expectation; this allows us to replace $A^{\mu}(s_{i,t},a_{i,t})$ with the rollout reward $r_i$, or, for lower variance, the group-centered reward $\hat{A}_i := r_i - \frac{1}{G}\sum_{j=1}^G r_j$.
For the second term, no rewards are needed: we compute the expectation directly over the logged behavior distribution $\mu(\cdot\mid s_{i,t})$ (in top-$K$-plus-tail form; Appendix~\ref{app:topk}).
Averaging over the $N$ rollout tokens yields the \Ours loss:
\begin{equation}
\mathcal{L}_{\mathrm{NPO}}(\theta;\phi_k)
= \mathbb{E}_{x,\{y_i\}\sim\mu}\!\left[\frac{1}{N}\sum_{i,t}\left(
-\hat{A}_i\,h_\theta(s_{i,t},a_{i,t})
+ \frac{1}{2}\mathbb{E}_{v\sim\mu(\cdot\mid s_{i,t})}\!\left[h_\theta(s_{i,t},v)^2\right]\right)\right].
\label{eq:npo_objective}
\end{equation}
Appendix~\ref{app:derivation} provides the full derivation, support conditions, and finite-$G$ group-mean scaling.
Algorithm~\ref{alg:npo} updates the learner using Eq.~\eqref{eq:npo_objective}, then updates the anchor using Eq.~\eqref{eq:nesterov_anchor}.

\begin{algorithm}[t]
\caption{Nesterov Policy Optimization (\Ours)}
\label{alg:npo}
\begin{algorithmic}[1]
\STATE \textbf{Input:} base policy $\theta_0$, memory decay $\beta \in [0,1)$, lookahead weight $\alpha \in [0,1)$, updates $K$.
\STATE Initialize $m_0 \leftarrow \theta_0$, $\phi_0 \leftarrow \theta_0$.
\FOR{$k = 0, \dots, K-1$}
    \STATE Receive rollouts $\{(y_i, r_i)\}_{i=1}^G \sim \mu(\cdot\mid x)$ with logged behavior distributions $\mu(\cdot\mid s_{i,t})$.
    \STATE $\hat{A}_i \leftarrow r_i - \frac{1}{G}\sum_{j=1}^G r_j$ \hfill $\triangleright$ group-centered rewards
    \STATE Compute $\mu$-centered log-ratios $h_{\theta}(s_{i,t}, a)$ against frozen $\pi_{\phi_k}$ \hfill $\triangleright$ Eq.~\eqref{eq:npo_centered_ratio}
    \STATE $\hat{\mathcal{L}}(\theta) \leftarrow \frac{1}{N}\sum_{i,t}\!\big(-\hat{A}_i h_\theta(s_{i,t},a_{i,t}) + \frac{1}{2}\mathbb{E}_{v\sim\mu(\cdot\mid s_{i,t})}[h_\theta(s_{i,t},v)^2]\big)$ \hfill $\triangleright$ Eq.~\eqref{eq:npo_objective}
    \STATE Update $\theta_k \to \theta_{k+1}$ by minimizing $\hat{\mathcal{L}}(\theta)$ over the batch
    \STATE $m_{k+1} \leftarrow \beta\, m_k + (1 - \beta)\,\theta_{k+1}$ \hfill $\triangleright$ Eq.~\eqref{eq:nesterov_anchor}
    \STATE $\phi_{k+1} \leftarrow \alpha\,\theta_{k+1} + (1 - \alpha)\,m_{k+1}$
\ENDFOR
\STATE \textbf{return} $\theta_K$
\end{algorithmic}
\end{algorithm}

\subsection{Analysis of \Ours}
\label{sec:theory}

\noindent\textbf{Gradient Structure: Anchor-Adjusted Advantage Times Centered Score.}
At a fixed state $s$, let $\mathcal{L}_{\mathrm{NPO}}(\theta;\phi_k\mid s)$ denote the statewise loss in Eq.~\eqref{eq:npo_sq_expand}. Holding the behavior policy, advantage, and anchor fixed, its gradient takes the form
\begin{equation}
\begin{aligned}
\nabla_\theta\mathcal{L}_{\mathrm{NPO}}(\theta;\phi_k\mid s)
&=-\mathbb{E}_{a\sim\mu(\cdot\mid s)}\!\Big[
\underbrace{\Big(A^{\mu}(s,a)-\log\tfrac{\pi_\theta(a\mid s)}{\pi_{\phi_k}(a\mid s)}
-D_{\mathrm{KL}}(\mu\Vert\pi_\theta)+D_{\mathrm{KL}}(\mu\Vert\pi_{\phi_k})\Big)}_{\text{anchor-adjusted advantage}}\\
&\qquad\times\underbrace{\Big(\nabla_\theta\log\pi_\theta(a\mid s)
-\mathbb{E}_{v\sim\mu(\cdot\mid s)}[\nabla_\theta\log\pi_\theta(v\mid s)]\Big)}_{\text{score centered under the behavior policy}}\Big],
\end{aligned}
\label{eq:npo_grad}
\end{equation}
where both KL divergences are conditional on $s$.
Equation~\eqref{eq:npo_grad} mirrors a standard policy gradient---an advantage multiplying a score---with two key modifications.
First, as in SC~\citep{scorecentering2026}, the score is centered under the behavior policy $\mu$ without importance ratios.
Second, the advantage is offset by the learner-to-anchor log-ratio (centered under $\mu$ by the two KL terms; Appendix~\ref{app:proofs}), which pulls the learner back toward the anchor $\pi_{\phi_k}$.
This structure also clarifies how \Ours relates to prior methods: when $\theta = \phi_k$, the anchor correction vanishes and Eq.~\eqref{eq:npo_grad} reduces to anchor-free SC; meanwhile, BPO~\citep{bpo2026} likewise builds on PMD, but enforces a sequence-level KL penalty anchored to the latest policy rather than a token-level penalty anchored to a Nesterov-updated policy.

\noindent\textbf{Roles of $\beta$ and $\alpha$.}
By Eq.~\eqref{eq:nesterov_anchor}, the anchor interpolates between the slow average and the learner, so
\begin{align}
\theta_k - \phi_k = (1 - \alpha)\,(\theta_k - m_k). \label{eq:displacement_identity}
\end{align}
The two hyperparameters thus play separate roles: $\beta$ sets how long the slow average remembers past iterates (about $(1-\beta)^{-1}$ updates), while $\alpha$ sets how close the anchor stays to the learner and thus how strongly the learner is pulled back.
Lowering $\beta$ alone would also bring the anchor closer, but only by forgetting older iterates; with lookahead, the anchor can stay close while retaining exponentially more weight on earlier iterates.
Setting $\alpha = 0$ yields a plain moving average ($\phi_k = m_k$), and further taking $\beta \to 1$ recovers the frozen anchor $\pi_0$.
Eliminating $m_k$ from Eq.~\eqref{eq:nesterov_anchor} gives an equivalent recurrence in $\phi$ alone:
\begin{align}
\phi_{k+1} = \beta\,\phi_k + (1-\beta)\,\theta_{k+1} + \alpha\,\beta\,(\theta_{k+1} - \theta_k), \label{eq:nesterov_recurrence}
\end{align}
which is a moving average augmented with a Nesterov-style velocity correction~\citep{nesterov1983method}.
\section{Experiments}
\label{sec:experiment}

\subsection{Experimental Setup}
\label{sec:exp_setup}

\noindent\textbf{Training settings.}
We train Qwen3.6-35B-A3B separately on Countdown, Math, and Agentic RL and run a Countdown ablation on Qwen3.5-2B. Both Countdown settings use five operands.
For Math, we train on DAPO-Math-17k~\citep{yu2025dapo}. For Agentic RL, we train jointly on ALFWorld~\citep{shridhar2021alfworld}, Sokoban, and WebShop~\citep{yao2022webshop}.
We train for $3{,}200$ policy updates on Countdown and Agentic RL and $1{,}600$ on Math and the ablation.
To study policy staleness, we generate rollouts asynchronously with vLLM~\citep{kwon2023vllm} and synchronize rollout weights every 32 policy updates.
To introduce training--inference mismatch, we simulate FP4 weight quantization (W4A16, group size 128) for training rollouts and use unquantized learner weights for evaluation.
We measure policy lag as the difference between the learner version and the latest version used to generate each trajectory.
For \Ours, mean lag is $2.73$ versions on Countdown, $1.64$ on Math, $5.85$ on Agentic RL, and $1.24$ in the default ablation run.

\noindent\textbf{Evaluation settings.}
We evaluate one training run per configuration at step 0 and every 160 updates, drawing eight samples per instance at temperature $1.0$.
We report Pass@1 and Best@8 on 256 held-out Countdown problems (128 for the ablation).
For Math, we average Pass@1 across AIME 2024--2026 (30 problems per year). For Agentic RL, we average success rates across environments (64 tasks each).
We report each method's peak task score and its perplexity shift at that step.
To assess general capability retention, we measure $\Delta\mathrm{PPL}=\mathrm{PPL}(\pi_\theta)-\mathrm{PPL}(\pi_0)$ on 701 documents (360 for the ablation) across nine domains. Positive values indicate a decline in general-text modeling.
See Figure~\ref{fig:3} for training trajectories and Appendix~\ref{app:experimental_protocols} for details and final scores (Table~\ref{tab:final_performance}).

\noindent\textbf{Compared methods.}
We compare \Ours against five baselines spanning importance-ratio clipping (GRPO~\citep{shao2024deepseekmath} and GSPO~\citep{zheng2025gspo}), score centering (SC and TIS-SC~\citep{scorecentering2026}), and PMD-based regression (BPO~\citep{bpo2026}).
\hypertarget{fn:norecomp}{}For GRPO and GSPO, the trainer recomputes token log-probabilities using the learner weights from the start of each synchronization cycle.
We also evaluate variants that use the rollout sampler's log-probabilities directly without trainer-side recomputation (GRPO$^\dagger$ on Countdown and Math, and GSPO$^\dagger$ on Math).
Within each main experiment, all methods share the same number of policy updates, batch size, synchronization schedule, and GPU allocation.
Across all three main experiments, \Ours uses fixed hyperparameters $(\beta,\alpha)=(0.99,0.90)$, a partition of the behavior distribution into the top 128 tokens and one tail group, and mean-centered group advantages~\citep{drgrpo}.
We vary $\beta$ and $\alpha$ only in the ablation study.

\subsection{Main Results}
\label{sec:exp_main}

\begin{figure*}[t]
    \centering
    \includegraphics[width=1.0\linewidth]{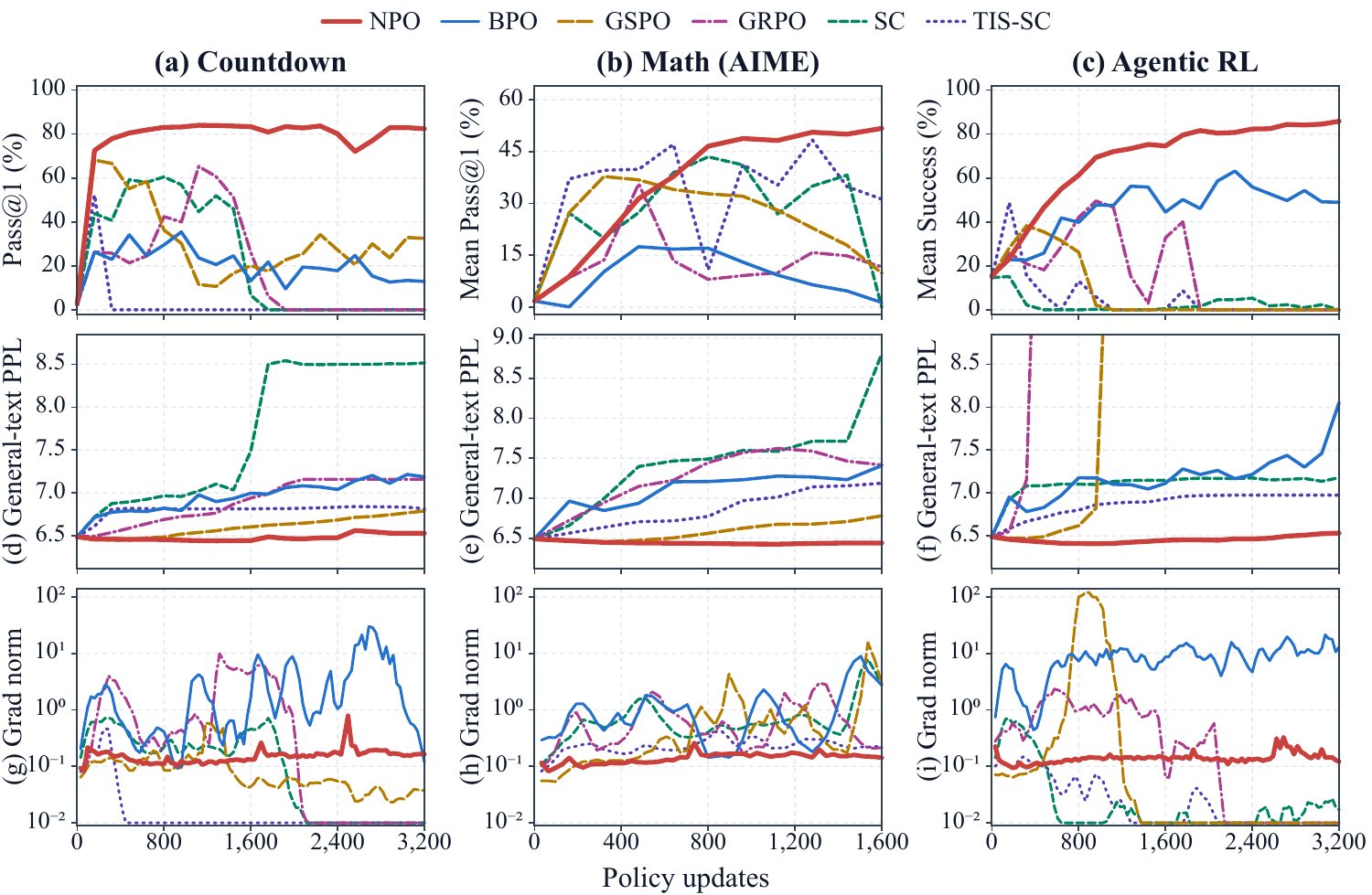}
    \caption{\textbf{Training dynamics.} Columns show Countdown, AIME 24--26, and Agentic RL from left to right. \textbf{(a--c)} Task performance, \textbf{(d--f)} general-text perplexity, and \textbf{(g--i)} actor gradient norm versus policy updates.}
    \label{fig:3}
\end{figure*}

\noindent\textbf{Countdown (Table~\ref{tab:countdown_35b}).}
\Ours reaches $83.98\%$ Pass@1 ($91.73\%$ Best@8) with $\Delta\mathrm{PPL}=-0.04$, outperforming the strongest baseline, GSPO ($68.16\%$), by $15.82$ percentage points. Crucially, this gain persists through the end of training: at $3{,}200$ updates, \Ours retains $82.42\%$ Pass@1 (PPL $6.53$), whereas GSPO and BPO fall to $32.52\%$ and $12.94\%$, and GRPO, SC, and TIS-SC collapse to nearly $0\%$ while SC drifts to PPL $8.52$ (Figure~\ref{fig:3}~(a, d)). For GRPO\norecomp, training--inference quantization mismatch distorts the importance ratios and triggers excessive clipping, lowering GRPO's peak Pass@1 from $65.28\%$ to $36.91\%$ ($30.18\%$ final).

\begin{table}[t]
    \setlength{\tabcolsep}{9.0pt}
    \footnotesize\centering
    \caption{Countdown performance.}
    \begin{tabular}{lccc}
\toprule
Algorithm & Pass@1 (\%) $\uparrow$ & Best@8 (\%) $\uparrow$ & $\Delta\mathrm{PPL}$ $\downarrow$ \\
\midrule
Base Model ($\pi_0$) & 2.76 & 12.47 & $0.00$ \\
\midrule
GRPO~\citep{shao2024deepseekmath} & 65.28 & 81.63 & $+0.25$ \\
GRPO\norecomp & 36.91 & 43.15 & $+0.79$ \\
GSPO~\citep{zheng2025gspo} & 68.16 & 87.09 & $-0.02$ \\
SC~\citep{scorecentering2026} & 60.50 & 68.41 & $+0.48$ \\
TIS-SC~\citep{scorecentering2026} & 52.29 & 73.02 & $+0.12$ \\
BPO~\citep{bpo2026} & 35.45 & 64.39 & $+0.31$ \\
\midrule
\Ours\ (Ours) & \textbf{83.98} & \textbf{91.73} & $\mathbf{-0.04}$ \\
\bottomrule
\end{tabular}
    \label{tab:countdown_35b}
\end{table}

\noindent\textbf{AIME 24--26 (Table~\ref{tab:aime_35b}).}
\Ours achieves the highest mean Pass@1 ($51.67\%$) at the final update and leads across all three years while keeping $\Delta\mathrm{PPL}=-0.05$. By contrast, the strongest baseline, TIS-SC, peaks at $48.33\%$ with $\Delta\mathrm{PPL}=+0.65$, and every baseline degrades after its peak to finish between $0.00\%$ and $31.25\%$ (Figure~\ref{fig:3}~(b, e)). As on Countdown, skipping trainer-side recomputation reduces mean Pass@1 from $35.69\%$ to $6.39\%$ for GRPO (GRPO\norecomp) and from $37.78\%$ to $9.17\%$ for GSPO (GSPO\norecomp).

\begin{table}[t]
    \setlength{\tabcolsep}{6.2pt}
    \footnotesize\centering
    \caption{AIME 24--26 performance.}
    \begin{tabular}{lccccc}
\toprule
\multirow{2}{*}{Algorithm} & \multicolumn{3}{c}{AIME Pass@1 (\%) $\uparrow$} & \multirow{2}{*}{Mean (\%) $\uparrow$} & \multirow{2}{*}{$\Delta\mathrm{PPL}$ $\downarrow$} \\
\cmidrule(lr){2-4}
 & 2024 & 2025 & 2026 & & \\
\midrule
Base Model ($\pi_0$) & 3.49 & 0.89 & 1.04 & 1.81 & $0.00$ \\
\midrule
GRPO~\citep{shao2024deepseekmath} & 40.42 & 31.67 & 35.00 & 35.69 & $+0.66$ \\
GRPO\norecomp & 11.25 & 6.25 & 1.67 & 6.39 & $+0.20$ \\
GSPO~\citep{zheng2025gspo} & 42.50 & 34.58 & 36.25 & 37.78 & $-0.04$ \\
GSPO\norecomp & 13.75 & 9.58 & 4.17 & 9.17 & $-0.02$ \\
SC~\citep{scorecentering2026} & 55.83 & 39.17 & 35.42 & 43.47 & $+1.00$ \\
TIS-SC~\citep{scorecentering2026} & 56.25 & 40.83 & 47.92 & 48.33 & $+0.65$ \\
BPO~\citep{bpo2026} & 20.42 & 14.17 & 17.92 & 17.50 & $+0.45$ \\
\midrule
\Ours\ (Ours) & \textbf{56.67} & \textbf{46.67} & \textbf{51.67} & \textbf{51.67} & $\mathbf{-0.05}$ \\
\bottomrule
\end{tabular}
    \label{tab:aime_35b}
\end{table}

\noindent\textbf{Agentic RL (Table~\ref{tab:agentic_35b}).}
\Ours achieves $85.81\%$ mean success with $\Delta\mathrm{PPL}=+0.04$, outperforming the strongest baseline, BPO ($63.15\%$, $\Delta\mathrm{PPL}=+0.68$), by $22.66$ percentage points. This advantage holds across all three environments and is most pronounced on Sokoban ($88.67\%$ versus $40.62\%$). Because training jointly mixes three distinct environments, \Ours's minimal-drift updates also mitigate cross-task interference, allowing skills from all three domains to improve concurrently rather than overwriting one another. Meanwhile, the remaining baselines suffer severe instability under the higher policy staleness of multi-turn rollouts: GRPO peaks at $49.54\%$ with $\Delta\mathrm{PPL}=+63.21$ before its perplexity spikes to $464$ (ending at $294$), while SC, TIS-SC, and GSPO all collapse to $0.00\%$ by $3{,}200$ updates, with GSPO drifting to PPL $18.56$ (Figure~\ref{fig:3}~(c, f)).

\begin{table}[t]
    \setlength{\tabcolsep}{6.0pt}
    \footnotesize\centering
    \caption{Agentic RL performance.}
    \begin{tabular}{lccccc}
\toprule
\multirow{2}{*}{Algorithm} & \multicolumn{3}{c}{Success Rate (\%) $\uparrow$} & \multirow{2}{*}{Mean (\%) $\uparrow$} & \multirow{2}{*}{$\Delta\mathrm{PPL}$ $\downarrow$} \\
\cmidrule(lr){2-4}
 & ALFWorld & Sokoban & WebShop & & \\
\midrule
Base Model ($\pi_0$) & 31.41 & 8.66 & 4.62 & 14.90 & $0.00$ \\
\midrule
GRPO~\citep{shao2024deepseekmath} & 66.80 & 27.73 & 54.10 & 49.54 & $+63.21$ \\
GSPO~\citep{zheng2025gspo} & 50.39 & 20.51 & 43.95 & 38.28 & $\mathbf{-0.02}$ \\
SC~\citep{scorecentering2026} & 37.11 & 6.45 & 1.95 & 15.17 & $+0.43$ \\
TIS-SC~\citep{scorecentering2026} & 74.02 & 11.13 & 61.13 & 48.76 & $+0.10$ \\
BPO~\citep{bpo2026} & 74.41 & 40.62 & 74.41 & 63.15 & $+0.68$ \\
\midrule
\Ours\ (Ours) & \textbf{88.87} & \textbf{88.67} & \textbf{79.88} & \textbf{85.81} & $+0.04$ \\
\bottomrule
\end{tabular}
    \label{tab:agentic_35b}
\end{table}

\noindent\textbf{Training dynamics and forgetting analysis.}
Figure~\ref{fig:3} reveals two consistent failure modes across all five baselines under asynchronous FP4 training.
First, post-peak collapse and gradient instability: every baseline peaks and then degrades as drift compounds (Figure~\ref{fig:3}~(a--c)), mirrored by erratic actor gradient norms---BPO oscillates across orders of magnitude, while GSPO, GRPO, SC, and TIS-SC spike before collapsing toward zero gradient once accuracy vanishes on Countdown and Agentic RL (Figure~\ref{fig:3}~(g--i)). In contrast, \Ours maintains tightly bounded gradient norms ($\approx 0.14$--$0.16$ median) and improves steadily without late-stage collapse.
Second, general-text perplexity drift: baselines incur steady or catastrophic perplexity increases on the nine-domain corpus, whereas \Ours keeps final $\Delta\mathrm{PPL}$ within $[-0.05, +0.04]$ across all three tasks (Figure~\ref{fig:3}~(d--f)).

\begin{figure*}[t]
    \centering
    \includegraphics[width=1.0\linewidth]{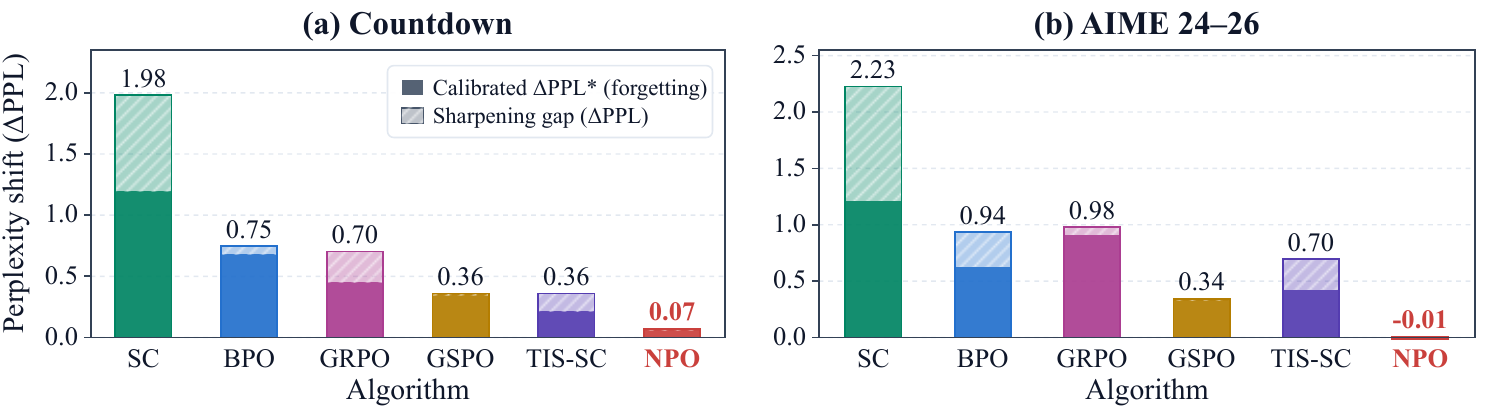}
    \caption{\textbf{Forgetting versus output sharpening on Qwen3.6-35B-A3B.} Final temperature-calibrated shift $\Delta\mathrm{PPL}^*$ (solid, genuine capability loss) and sharpening gap (hatched, removable by global temperature scaling) on \textbf{(a)} Countdown and \textbf{(b)} AIME 24--26; the number above each bar is their sum (Appendix~\ref{app:extra_metrics}).}
    \label{fig:forgetting_decomp}
\end{figure*}

\noindent\textbf{Output sharpening decomposition and the role of PMD regularization.}
To separate genuine capability loss from mere logit temperature scaling, we fit a single global temperature $\tau^*$ on the nine-domain corpus for each checkpoint and report the temperature-calibrated shift $\Delta\mathrm{PPL}^*$ (genuine forgetting) together with the sharpening gap that temperature rescaling removes (Figure~\ref{fig:forgetting_decomp}; Appendix~\ref{app:extra_metrics}).
Across all three tasks, baselines retain substantial genuine forgetting even after optimal recalibration---SC retains $\Delta\mathrm{PPL}^* = +1.20$ on Countdown and $+1.21$ on AIME 24--26, while GRPO retains $+82.20$ and GSPO $+7.14$ on Agentic RL---whereas \Ours keeps final $\Delta\mathrm{PPL}^*$ within $[-0.01, +0.10]$ across all three tasks, confirming that the Nesterov moving anchor suppresses genuine capability degradation rather than merely rescaling logits.
Figure~\ref{fig:forgetting_decomp} also highlights a structural contrast in output sharpening across algorithm families.
In logit space, the PMD variance regularizer equals $\frac{1}{2}\operatorname{Var}_{v\sim\mu}(z_\theta - z_{\phi_k})$ (Appendix~\ref{app:derivation}), so any radial logit inflation $z_\theta = \gamma z_{\phi_k}$ ($\gamma > 1$, i.e., temperature sharpening) incurs a quadratic penalty proportional to $(\gamma - 1)^2\operatorname{Var}_{v\sim\mu}(z_{\phi_k})$.
Unlike unanchored linear policy gradients (SC, GRPO, TIS-SC), which lack this restoring force and incur sizable sharpening gaps, PMD-based objectives directly regulate logit scale.
Because \Ours evaluates this variance analytically over $\mu(\cdot\mid s)$ at every token and anchors to the long-memory Nesterov policy $\phi_k$, its final sharpening gap stays near zero ($0.00$--$0.01$ PPL across all three 35B tasks), whereas BPO's sampled sequence-level penalty with a resetting reference still permits gradual sharpening ($0.07$--$0.31$ PPL).
GSPO exhibits a small sharpening gap on Countdown and AIME 24--26 ($0.01$ PPL) for a different reason: its tight sequence-level clipping curtails positive updates and flattens the output distribution rather than sharpening it, while still suffering genuine forgetting ($\Delta\mathrm{PPL}^* = +0.36$ and $+0.33$) and a late-stage accuracy drop.

\subsection{Ablation}
\label{sec:exp_ablation}

\begin{table}[t]
    \setlength{\tabcolsep}{8.0pt}
    \footnotesize\centering
    \caption{Ablation results on Countdown.}
    \begin{tabular}{lccc}
\toprule
Variant & Pass@1 (\%) $\uparrow$ & Best@8 (\%) $\uparrow$ & $\Delta\mathrm{PPL}$ $\downarrow$ \\
\midrule
Base Model ($\pi_0$) & 0.29 & 1.48 & $0.00$ \\
\midrule
$\beta{=}0.96,\ \alpha{=}0.90$ & 53.71 & 63.23 & $+2.57$ \\
$\beta{=}0.999,\ \alpha{=}0.90$ & 62.70 & 76.68 & $+1.16$ \\
\midrule
$\beta{=}0.99,\ \alpha{=}0.50$ & 52.83 & 77.34 & $\mathbf{+0.94}$ \\
$\beta{=}0.99,\ \alpha{=}0.99$ & 23.93 & 47.26 & $+1.91$ \\
\midrule
\Ours\ ($\beta{=}0.99,\ \alpha{=}0.90$) & \textbf{64.55} & \textbf{77.51} & $+1.78$ \\
\bottomrule
\end{tabular}
    \label{tab:sync_ablation}
\end{table}

\begin{figure*}[t]
    \centering
    \includegraphics[width=1.0\linewidth]{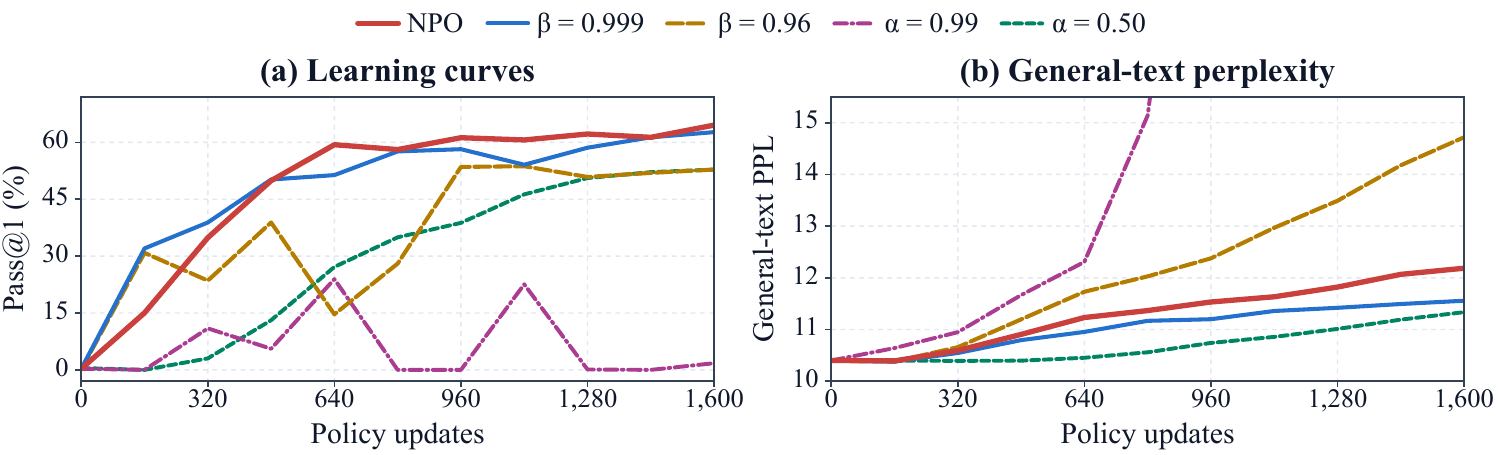}
    \caption{\textbf{Ablation.} \textbf{(a)} Validation Pass@1 and \textbf{(b)} general-text perplexity versus policy updates. Panel (b) shows PPL from $10$ to $15.5$ to distinguish the nondivergent runs. Parameter labels indicate the change from the default.}
    \label{fig:4}
\end{figure*}

\noindent\textbf{Memory decay.} Shortening anchor memory ($\beta=0.96$) reduces Pass@1 from $64.55\%$ to $53.71\%$ and raises $\Delta\mathrm{PPL}$ to $+2.57$, with perplexity reaching $14.72$ by the final update (Table~\ref{tab:sync_ablation}, Figure~\ref{fig:4}). Conversely, extending memory ($\beta=0.999$) lowers $\Delta\mathrm{PPL}$ from $+1.78$ to $+1.16$ at a modest accuracy trade-off ($62.70\%$ versus $64.55\%$).

\noindent\textbf{Lookahead.} Reducing lookahead to $\alpha=0.50$ tightens the pullback and lowers $\Delta\mathrm{PPL}$ to $+0.94$, but slows task progress ($52.83\%$ Pass@1). Pushing lookahead too close to $1$ ($\alpha=0.99$) weakens regularization excessively: Pass@1 peaks at $23.93\%$ before collapsing to $1.76\%$, while perplexity diverges (Figure~\ref{fig:4}). Overall, the default $(\beta,\alpha)=(0.99,0.90)$ achieves the best balance, attaining the highest Pass@1 ($64.55\%$) among all tested variants.

\noindent\textbf{Anchor strength.} Both ways of tightening the anchor in Table~\ref{tab:sync_ablation}---longer memory ($\beta=0.999$) and smaller lookahead ($\alpha=0.50$)---reduce $\Delta\mathrm{PPL}$ at the cost of lower Pass@1, confirming that a stronger anchor constraint curbs perplexity drift while limiting task performance.

\section{Conclusion}
\label{sec:conclusion}

We introduced Nesterov Policy Optimization (\Ours), an off-policy RL algorithm derived from Policy Mirror Descent with a Nesterov-updated anchor policy.
Under realistic post-training conditions characterized by asynchronous rollouts, policy staleness, and training--inference mismatch, existing unanchored methods suffer from gradient instability, training collapse, and severe perplexity drift.
To resolve these failure modes and balance task gains against forgetting, \Ours combines slow parameter averaging to damp short-term drift with Nesterov lookahead to track the current policy, and regularizes updates toward this moving anchor through a ratio-free mirror-descent objective that stabilizes learning from stale, mismatched rollouts.
Across reasoning, mathematical problem solving, and multi-environment agentic RL benchmarks, \Ours steadily advances task-specific capability without late-stage collapse while keeping general capability close to the base model.
More broadly, our findings suggest that principled anchor dynamics offer a simple, scalable foundation for continual and multi-domain LLM post-training, enabling sustained task-specific improvement without eroding general capability.

\clearpage
\bibliography{main}
\bibliographystyle{alpha}

\clearpage
\appendix
\section{Detailed Derivations}

This appendix expands the derivations in Sections~\ref{sec:derivation} and~\ref{sec:theory} using the exact notation of Section~\ref{sec:method}.

\subsection{Practical Training Objective (Section~\ref{sec:derivation})}
\label{app:derivation}

\noindent\textbf{Solving the statewise PMD subproblem (Eq.~\eqref{eq:pmd_subproblem}).}
For a fixed behavior policy $\mu$, the outer expectation over $s\sim\mu$ in Eq.~\eqref{eq:pmd_subproblem} does not depend on $\theta$, so the objective decouples across visited states $s$.
Fix a visited state $s$.
Maximizing the inner objective over action distributions $\pi(\cdot\mid s)$ on $\mathcal{V}$ subject to $\sum_{a\in\mathcal{V}}\pi(a\mid s) = 1$ and $\pi(a\mid s) \ge 0$,
\begin{align}
\max_{\pi(\cdot\mid s)}\;
\sum_{a\in\mathcal{V}} \pi(a\mid s)\,A^{\mu}(s,a)
- \sum_{a\in\mathcal{V}} \pi(a\mid s)\log\frac{\pi(a\mid s)}{\pi_{\phi_k}(a\mid s)},
\end{align}
is a strictly concave optimization problem because $\pi(\cdot\mid s) \mapsto -D_{\mathrm{KL}}(\pi(\cdot\mid s)\,\Vert\,\pi_{\phi_k}(\cdot\mid s))$ is strictly concave and the advantage expectation is linear in $\pi(\cdot\mid s)$.
Since $\pi_{\phi_k}(a\mid s) > 0$ for all $a\in\mathcal{V}$, the maximizer lies in the interior of the probability simplex.
Introducing a Lagrange multiplier $\lambda \in \mathbb{R}$ for $\sum_{a\in\mathcal{V}}\pi(a\mid s) = 1$ and setting the partial derivative with respect to $\pi(a\mid s)$ to zero gives
\begin{align}
A^{\mu}(s,a) - \log\frac{\pi(a\mid s)}{\pi_{\phi_k}(a\mid s)} - 1 - \lambda = 0
\quad\Longrightarrow\quad
\pi(a\mid s) = \pi_{\phi_k}(a\mid s)\exp\!\big(A^{\mu}(s,a) - 1 - \lambda\big).
\end{align}
Summing over $v\in\mathcal{V}$ and enforcing $\sum_{v\in\mathcal{V}}\pi(v\mid s) = 1$ yields $\exp(1 + \lambda) = Z_k(s) := \sum_{v\in\mathcal{V}}\pi_{\phi_k}(v\mid s)\exp(A^{\mu}(s,v))$.
Assuming this maximizer is realizable by $\pi_\theta$, the optimal update satisfies
\begin{align}
\pi_{\theta_{k+1}}(a\mid s) = \frac{\pi_{\phi_k}(a\mid s)\exp(A^{\mu}(s,a))}{Z_k(s)}.
\end{align}

\noindent\textbf{Residual variance and support conditions.}
Taking logarithms of the optimal update gives
\begin{align}
\log\frac{\pi_{\theta_{k+1}}(a\mid s)}{\pi_{\phi_k}(a\mid s)} - A^{\mu}(s,a) = -\log Z_k(s),
\end{align}
whose right-hand side is constant across actions $a$.
Under the behavior distribution $\mu(\cdot\mid s)$, the residual variance
\begin{align}
\frac{1}{2}\operatorname{Var}_{a\sim\mu(\cdot\mid s)}\!\left(\log\frac{\pi_\theta(a\mid s)}{\pi_{\phi_k}(a\mid s)} - A^{\mu}(s,a)\right) \ge 0
\end{align}
equals zero if and only if $\log\frac{\pi_\theta(a\mid s)}{\pi_{\phi_k}(a\mid s)} - A^{\mu}(s,a)$ is constant on $\operatorname{supp}(\mu(\cdot\mid s))$; that is, there exists $c(s) \in \mathbb{R}$ such that
\begin{align}
\log\frac{\pi_\theta(a\mid s)}{\pi_{\phi_k}(a\mid s)} - A^{\mu}(s,a) = c(s)
\quad\Longleftrightarrow\quad
\pi_\theta(a\mid s) = e^{c(s)}\,\pi_{\phi_k}(a\mid s)\exp\!\big(A^{\mu}(s,a)\big)
\end{align}
for all $a \in \operatorname{supp}(\mu(\cdot\mid s))$, so $\pi_\theta(\cdot\mid s) \propto \pi_{\theta_{k+1}}(\cdot\mid s)$ on $\operatorname{supp}(\mu(\cdot\mid s))$.
When $\mu(\cdot\mid s)$ has full support on $\mathcal{V}$, summing both sides over $a\in\mathcal{V}$ and using $\sum_{a\in\mathcal{V}}\pi_\theta(a\mid s) = 1$ uniquely fixes $e^{c(s)} = 1/Z_k(s)$, recovering $\pi_\theta(\cdot\mid s) = \pi_{\theta_{k+1}}(\cdot\mid s)$ as the unique minimizer.

\noindent\textbf{Variance expansion (Eq.~\eqref{eq:npo_sq_expand}) and logit-space form.}
Setting $X = \log\frac{\pi_\theta(a\mid s)}{\pi_{\phi_k}(a\mid s)}$ and $Y = A^{\mu}(s,a)$ in $\operatorname{Var}(X - Y) = \operatorname{Var}(X) - 2\operatorname{Cov}(X, Y) + \operatorname{Var}(Y)$ and multiplying by $\frac{1}{2}$ yields Eq.~\eqref{eq:npo_sq_expand}:
\begin{align}
\frac{1}{2}\operatorname{Var}_{a\sim\mu(\cdot\mid s)}\!\left(\log\frac{\pi_\theta(a\mid s)}{\pi_{\phi_k}(a\mid s)} - A^{\mu}(s,a)\right)
&= -\operatorname{Cov}_{a\sim\mu(\cdot\mid s)}\!\left(A^{\mu}(s,a),\,\log\frac{\pi_\theta(a\mid s)}{\pi_{\phi_k}(a\mid s)}\right) \nonumber\\
&\quad + \frac{1}{2}\operatorname{Var}_{a\sim\mu(\cdot\mid s)}\!\left(\log\frac{\pi_\theta(a\mid s)}{\pi_{\phi_k}(a\mid s)}\right) \nonumber\\
&\quad + \frac{1}{2}\operatorname{Var}_{a\sim\mu(\cdot\mid s)}\!\big(A^{\mu}(s,a)\big).
\end{align}
The last term is independent of $\theta$.
The second term is nonnegative and vanishes if and only if $\log\frac{\pi_\theta(a\mid s)}{\pi_{\phi_k}(a\mid s)}$ is constant on $\operatorname{supp}(\mu(\cdot\mid s))$, i.e., $\pi_\theta(\cdot\mid s) \propto \pi_{\phi_k}(\cdot\mid s)$ on $\operatorname{supp}(\mu(\cdot\mid s))$ ($\pi_\theta(\cdot\mid s) = \pi_{\phi_k}(\cdot\mid s)$ under full support).
Moreover, denoting the pre-softmax logits at state $s$ by $z_\theta$ and $z_{\phi_k}$ (so $\log\pi_\theta(v\mid s) = z_\theta(v) - \log\sum_{u\in\mathcal{V}}e^{z_\theta(u)}$), the action-independent log-partition functions cancel inside any variance over $v$:
\begin{align}
\frac{1}{2}\operatorname{Var}_{v\sim\mu(\cdot\mid s)}\!\left(\log\frac{\pi_\theta(v\mid s)}{\pi_{\phi_k}(v\mid s)}\right)
= \frac{1}{2}\operatorname{Var}_{v\sim\mu(\cdot\mid s)}\!\big(z_\theta - z_{\phi_k}\big),
\end{align}
which is an exact quadratic in $z_\theta$ with constant positive-semidefinite Hessian $\mathrm{Diag}(\mu(\cdot\mid s)) - \mu(\cdot\mid s)\mu(\cdot\mid s)^\top$.

\noindent\textbf{Rewriting Eq.~\eqref{eq:npo_sq_expand} with $h_\theta(s,a)$ (Eq.~\eqref{eq:npo_centered_ratio}).}
By Eq.~\eqref{eq:npo_centered_ratio}, $h_\theta(s,a) := \log\frac{\pi_\theta(a\mid s)}{\pi_{\phi_k}(a\mid s)} - \mathbb{E}_{v\sim\mu(\cdot\mid s)}\!\left[\log\frac{\pi_\theta(v\mid s)}{\pi_{\phi_k}(v\mid s)}\right]$ satisfies $\mathbb{E}_{a\sim\mu(\cdot\mid s)}[h_\theta(s,a)] = 0$.
Hence
\begin{align}
\operatorname{Var}_{a\sim\mu(\cdot\mid s)}\!\left(\log\frac{\pi_\theta(a\mid s)}{\pi_{\phi_k}(a\mid s)}\right)
= \mathbb{E}_{a\sim\mu(\cdot\mid s)}\!\big[h_\theta(s,a)^2\big],
\end{align}
and, since $\mathbb{E}_{a\sim\mu(\cdot\mid s)}[A^{\mu}(s,a)] = 0$,
\begin{align}
\operatorname{Cov}_{a\sim\mu(\cdot\mid s)}\!\left(A^{\mu}(s,a),\,\log\frac{\pi_\theta(a\mid s)}{\pi_{\phi_k}(a\mid s)}\right)
&= \mathbb{E}_{a\sim\mu(\cdot\mid s)}\!\Big[\big(A^{\mu}(s,a) - \mathbb{E}_{v\sim\mu(\cdot\mid s)}[A^{\mu}(s,v)]\big)\,h_\theta(s,a)\Big] \nonumber\\
&= \mathbb{E}_{a\sim\mu(\cdot\mid s)}\!\big[A^{\mu}(s,a)\,h_\theta(s,a)\big].
\end{align}

\noindent\textbf{Rollout estimation and finite-$G$ group-mean scaling (Eq.~\eqref{eq:npo_objective}).}
For each prompt $x$, draw $G \ge 2$ conditionally independent rollouts $\{y_i\}_{i=1}^G \sim \mu(\cdot\mid x)$ with undiscounted terminal rewards $\{r_i\}_{i=1}^G$, where $a_{i,t}$ is the $t$-th token of $y_i$ and $s_{i,t}$ is its preceding context.
At token $(s_{i,t}, a_{i,t})$, we have $\mathbb{E}[r_i \mid s_{i,t}, a_{i,t}] = Q^{\mu}(s_{i,t}, a_{i,t}) = A^{\mu}(s_{i,t}, a_{i,t}) + V^{\mu}(s_{i,t})$.
Because $\mathbb{E}_{a\sim\mu(\cdot\mid s_{i,t})}[h_\theta(s_{i,t},a)] = 0$, the state baseline $V^{\mu}(s_{i,t})$ drops out by the tower property:
\begin{align}
\mathbb{E}\!\big[r_i\,h_\theta(s_{i,t}, a_{i,t}) \mid s_{i,t}\big]
&= \mathbb{E}_{a\sim\mu(\cdot\mid s_{i,t})}\!\big[\big(A^{\mu}(s_{i,t},a) + V^{\mu}(s_{i,t})\big)\,h_\theta(s_{i,t},a)\big] \nonumber\\
&= \mathbb{E}_{a\sim\mu(\cdot\mid s_{i,t})}\!\big[A^{\mu}(s_{i,t},a)\,h_\theta(s_{i,t},a)\big].
\end{align}
For the group-centered reward $\hat{A}_i := r_i - \frac{1}{G}\sum_{j=1}^G r_j$, algebraic rearrangement gives
\begin{align}
\hat{A}_i = \frac{G-1}{G}\!\left(r_i - \frac{1}{G-1}\sum_{j\neq i} r_j\right).
\end{align}
Since $\{r_j\}_{j\neq i}$ are conditionally independent of $y_i$ given $x$, $\mathbb{E}\!\left[\frac{1}{G-1}\sum_{j\neq i} r_j \mid s_{i,t}, a_{i,t}\right] = \mathbb{E}[r_1 \mid x]$ is independent of $a_{i,t}$ and therefore vanishes upon multiplication by $h_\theta(s_{i,t}, a_{i,t})$ and expectation over $a_{i,t}\sim\mu(\cdot\mid s_{i,t})$.
It follows that
\begin{align}
\mathbb{E}\!\big[\hat{A}_i\,h_\theta(s_{i,t}, a_{i,t}) \mid s_{i,t}\big]
= \frac{G-1}{G}\,\mathbb{E}_{a\sim\mu(\cdot\mid s_{i,t})}\!\big[A^{\mu}(s_{i,t},a)\,h_\theta(s_{i,t},a)\big],
\end{align}
so using $\hat{A}_i$ in Eq.~\eqref{eq:npo_objective} scales the expected reward term by $\frac{G-1}{G}$ ($\frac{7}{8}$ at $G=8$), while the variance term $\frac{1}{2}\mathbb{E}_{v\sim\mu(\cdot\mid s_{i,t})}[h_\theta(s_{i,t},v)^2]$ is evaluated directly over $\mu(\cdot\mid s_{i,t})$ with no reward sampling variance.

\subsection{Statewise Gradient Derivation (Eq.~\eqref{eq:npo_grad})}
\label{app:proofs}

Fix a visited state $s$.
Dropping the $\theta$-independent term $\frac{1}{2}\operatorname{Var}_{a\sim\mu(\cdot\mid s)}(A^{\mu}(s,a))$ from Eq.~\eqref{eq:npo_sq_expand} and substituting the $h_\theta(s,a)$ identities above gives the statewise loss
\begin{align}
\mathcal{L}_{\mathrm{NPO}}(\theta;\phi_k\mid s)
= -\mathbb{E}_{a\sim\mu(\cdot\mid s)}\!\big[A^{\mu}(s,a)\,h_\theta(s,a)\big]
+ \frac{1}{2}\mathbb{E}_{a\sim\mu(\cdot\mid s)}\!\big[h_\theta(s,a)^2\big].
\end{align}
Holding the behavior policy $\mu(\cdot\mid s)$, advantage $A^{\mu}(s,a)$, and anchor $\pi_{\phi_k}(\cdot\mid s)$ fixed, $\nabla_\theta\log\pi_{\phi_k}(a\mid s) = 0$, so differentiating Eq.~\eqref{eq:npo_centered_ratio} with respect to $\theta$ yields the $\mu$-centered score:
\begin{align}
\nabla_\theta h_\theta(s,a)
&= \nabla_\theta\log\frac{\pi_\theta(a\mid s)}{\pi_{\phi_k}(a\mid s)}
- \mathbb{E}_{v\sim\mu(\cdot\mid s)}\!\left[\nabla_\theta\log\frac{\pi_\theta(v\mid s)}{\pi_{\phi_k}(v\mid s)}\right] \nonumber\\
&= \nabla_\theta\log\pi_\theta(a\mid s)
- \mathbb{E}_{v\sim\mu(\cdot\mid s)}\!\big[\nabla_\theta\log\pi_\theta(v\mid s)\big].
\label{eq:app_grad_h}
\end{align}
Because the expectation over $a\sim\mu(\cdot\mid s)$ does not depend on $\theta$, differentiating $\mathcal{L}_{\mathrm{NPO}}(\theta;\phi_k\mid s)$ term by term under the expectation gives
\begin{align}
\nabla_\theta\mathcal{L}_{\mathrm{NPO}}(\theta;\phi_k\mid s)
&= -\mathbb{E}_{a\sim\mu(\cdot\mid s)}\!\big[A^{\mu}(s,a)\,\nabla_\theta h_\theta(s,a)\big]
+ \mathbb{E}_{a\sim\mu(\cdot\mid s)}\!\big[h_\theta(s,a)\,\nabla_\theta h_\theta(s,a)\big] \nonumber\\
&= -\mathbb{E}_{a\sim\mu(\cdot\mid s)}\!\Big[\big(A^{\mu}(s,a) - h_\theta(s,a)\big)\,\nabla_\theta h_\theta(s,a)\Big].
\label{eq:app_grad_compact}
\end{align}
To express $h_\theta(s,a)$ in KL-difference form, add and subtract $\mathbb{E}_{v\sim\mu(\cdot\mid s)}[\log\mu(v\mid s)]$ inside Eq.~\eqref{eq:npo_centered_ratio}:
\begin{align}
h_\theta(s,a)
&= \log\frac{\pi_\theta(a\mid s)}{\pi_{\phi_k}(a\mid s)}
- \mathbb{E}_{v\sim\mu(\cdot\mid s)}\!\left[\log\frac{\pi_\theta(v\mid s)}{\mu(v\mid s)}\right]
+ \mathbb{E}_{v\sim\mu(\cdot\mid s)}\!\left[\log\frac{\pi_{\phi_k}(v\mid s)}{\mu(v\mid s)}\right] \nonumber\\
&= \log\frac{\pi_\theta(a\mid s)}{\pi_{\phi_k}(a\mid s)}
+ \mathbb{E}_{v\sim\mu(\cdot\mid s)}\!\left[\log\frac{\mu(v\mid s)}{\pi_\theta(v\mid s)}\right]
- \mathbb{E}_{v\sim\mu(\cdot\mid s)}\!\left[\log\frac{\mu(v\mid s)}{\pi_{\phi_k}(v\mid s)}\right] \nonumber\\
&= \log\frac{\pi_\theta(a\mid s)}{\pi_{\phi_k}(a\mid s)}
+ D_{\mathrm{KL}}(\mu\Vert\pi_\theta) - D_{\mathrm{KL}}(\mu\Vert\pi_{\phi_k}),
\label{eq:app_kl_diff}
\end{align}
where both KL divergences are conditional on $s$.
Substituting Eq.~\eqref{eq:app_grad_h} and Eq.~\eqref{eq:app_kl_diff} into Eq.~\eqref{eq:app_grad_compact} directly yields Eq.~\eqref{eq:npo_grad}:
\begin{align}
\nabla_\theta\mathcal{L}_{\mathrm{NPO}}(\theta;\phi_k\mid s)
&= -\mathbb{E}_{a\sim\mu(\cdot\mid s)}\!\Big[
\Big(A^{\mu}(s,a) - \log\frac{\pi_\theta(a\mid s)}{\pi_{\phi_k}(a\mid s)}
- D_{\mathrm{KL}}(\mu\Vert\pi_\theta) + D_{\mathrm{KL}}(\mu\Vert\pi_{\phi_k})\Big) \nonumber\\
&\qquad\times\Big(\nabla_\theta\log\pi_\theta(a\mid s)
- \mathbb{E}_{v\sim\mu(\cdot\mid s)}[\nabla_\theta\log\pi_\theta(v\mid s)]\Big)\Big].
\end{align}
In particular, when $\theta = \phi_k$, both $\log\frac{\pi_\theta(a\mid s)}{\pi_{\phi_k}(a\mid s)} = 0$ and $D_{\mathrm{KL}}(\mu\Vert\pi_\theta) - D_{\mathrm{KL}}(\mu\Vert\pi_{\phi_k}) = 0$, so $h_\theta(s,a) \equiv 0$ and the gradient reduces to anchor-free SC:
\begin{align}
\nabla_\theta\mathcal{L}_{\mathrm{NPO}}(\theta;\phi_k\mid s)\Big|_{\theta = \phi_k}
&= -\mathbb{E}_{a\sim\mu(\cdot\mid s)}\!\Big[A^{\mu}(s,a) \nonumber\\
&\qquad\times\Big(\nabla_\theta\log\pi_\theta(a\mid s)
- \mathbb{E}_{v\sim\mu(\cdot\mid s)}[\nabla_\theta\log\pi_\theta(v\mid s)]\Big)\Big].
\end{align}

\section{Implementation and Experimental Details}
\label{app:topk}
\label{app:experimental_protocols}
\label{app:extra_metrics}

\noindent\textbf{Top-$K$+tail partition.}
To avoid storing full $|\mathcal{V}|$-dimensional behavior distributions $\mu(\cdot \mid s_{i,t})$, we record the sampler's top-$K$ token IDs $H_t$ ($K=128$) and their log-probabilities, collapsing $\mathcal{V}\setminus H_t$ into one tail bucket with mass $\mu_{\mathrm{tail},t} = 1 - \sum_{v\in H_t}\mu(v\mid s_{i,t})$.
For $p \in \{\pi_\theta, \pi_{\phi_k}\}$, the tail log-mass is computed in FP64 as $\log p_{\mathrm{tail},t} = \mathrm{logsumexp}_{v \notin H_t}(z_v) - \mathrm{logsumexp}_{v\in\mathcal{V}}(z_v)$.
The centering expectation and variance term are evaluated over this $(K+1)$-category partition, while the sampled token log-ratio uses the exact vocabulary-normalized log-probability of $a_{i,t}$.

\noindent\textbf{FP32 anchor maintenance.}
To avoid BF16 cancellation when $\alpha$ is close to $1$, we maintain $m_k$ in FP32 and materialize $\phi_{k+1} = \alpha\theta_{k+1} + (1-\alpha)m_{k+1}$ directly via Eq.~\eqref{eq:nesterov_anchor} rather than the eliminated recurrence~\eqref{eq:nesterov_recurrence}.

\noindent\textbf{Training protocol.}
Each 35B run uses 16 A100 80GB GPUs for training and 16 for rollouts. The 2B ablation uses 4 GPUs for training and 4 for rollouts.
All runs in Section~\ref{sec:exp_setup} use BF16 mixed precision and AdamW with a learning rate of $2\times10^{-6}$ for the 35B model and $5\times10^{-6}$ for the 2B model.
Each policy update consists of one optimizer step on 16 prompts with $G=8$ rollouts per prompt (128 trajectories), sampled at temperature $1$ and top-$p=1$.
We make one pass over each batch and update the \Ours anchor after every optimizer step.
The response limit is $4{,}096$ tokens for the 35B experiments and $2{,}048$ for the ablation.

\noindent\textbf{Asynchronous rollouts.}
Each synchronization cycle comprises 32 optimizer steps and advances the policy version by one.
We set the rollout warm-up to six cycles and the staleness limit to 16 cycles.
We simulate W4A16 quantization at each synchronization by rounding groups of 128 weights to scaled FP4 (E2M1) values and dequantizing them before inference.
Validation and perplexity evaluation use the unquantized learner weights.

\noindent\textbf{Policy lag.}
A trajectory can span multiple policy versions if generation resumes after a weight update.
Let $v_{\max}$ be the latest version used to generate a trajectory. At the start of synchronization cycle $c$ (numbered from 1), the learner has version $c-1$.
We define the lag of a trajectory consumed in that cycle as $(c-1)-v_{\max}$, the minimum lag across its tokens.
We average over trajectories within each cycle, then over all cycles except the first (cycles $2$--$100$ for Countdown and Agentic RL and $2$--$50$ for Math and the ablation).
Table~\ref{tab:policy_lag} reports mean lag by method.

\begin{table}[htbp]
    \centering\small
    \caption{Mean policy lag in versions on Qwen3.6-35B-A3B. A dagger marks variants that use sampler log-probabilities directly. Dashes indicate unreported combinations.}
    \label{tab:policy_lag}
    \begin{tabular}{lcccccccc}
        \toprule
        Task & GRPO & GRPO\norecomp & GSPO & GSPO\norecomp & SC & TIS-SC & BPO & \Ours \\
        \midrule
        Countdown  & 2.46 & 5.31 & 1.02 & --   & 1.60 & 1.19 & 1.20 & 2.73 \\
        Math       & 1.26 & 4.55 & 1.32 & 1.15 & 2.95 & 2.63 & 1.31 & 1.64 \\
        Agentic RL & 5.79 & --   & 5.82 & --   & 5.77 & 5.66 & 5.75 & 5.85 \\
        \bottomrule
    \end{tabular}
\end{table}

\noindent\textbf{Evaluation protocol.}
We report one training run per configuration in Section~\ref{sec:exp_setup}.
Including step 0, we evaluate 21 times for Countdown and Agentic RL and 11 times for Math and the ablation.
We select and report the peak on the same evaluation set, using Pass@1 for Countdown and the ablation, mean Pass@1 across years for Math, and mean success across environments for Agentic RL.
In Tables~\ref{tab:countdown_35b}--\ref{tab:sync_ablation}, all metrics in a method's row refer to the selected step. Each Base Model row averages the step-0 evaluations of the runs in its table.
Table~\ref{tab:final_performance} reports performance at the end of training for comparison.

\begin{table}[htbp]
    \centering\small
    \setlength{\tabcolsep}{5pt}
    \caption{Final performance on Qwen3.6-35B-A3B after $3{,}200$ updates for Countdown and Agentic RL and $1{,}600$ for Math. Task scores are percentages. A dagger marks variants that use sampler log-probabilities directly. Dashes indicate unreported combinations.}
    \label{tab:final_performance}
    \begin{tabular}{lcccccc}
        \toprule
        \multirow{2}{*}{Method} & \multicolumn{2}{c}{Countdown} & \multicolumn{2}{c}{AIME 24--26} & \multicolumn{2}{c}{Agentic RL} \\
        \cmidrule(lr){2-3}\cmidrule(lr){4-5}\cmidrule(lr){6-7}
        & Pass@1 $\uparrow$ & $\Delta\mathrm{PPL}\downarrow$ & Pass@1 $\uparrow$ & $\Delta\mathrm{PPL}\downarrow$ & Success $\uparrow$ & $\Delta\mathrm{PPL}\downarrow$ \\
        \midrule
        GRPO           & 0.00  & $+0.67$ & 11.67 & $+0.93$ & 0.00  & $+287.84$ \\
        GRPO\norecomp  & 30.18 & $+0.51$ & 1.53  & $+0.46$ & --    & -- \\
        GSPO           & 32.52 & $+0.30$ & 9.86  & $+0.29$ & 0.00  & $+12.07$ \\
        GSPO\norecomp  & --    & --      & 0.00  & $+0.44$ & --    & -- \\
        SC             & 0.05  & $+2.03$ & 0.00  & $+2.32$ & 0.00  & $+0.69$ \\
        TIS-SC         & 0.00  & $+0.33$ & 31.25 & $+0.70$ & 0.00  & $+0.48$ \\
        BPO            & 12.94 & $+0.70$ & 1.39  & $+0.92$ & 48.96 & $+1.56$ \\
        \midrule
        \Ours & \textbf{82.42} & $\mathbf{+0.04}$ & \textbf{51.67} & $\mathbf{-0.05}$ & \textbf{85.81} & $\mathbf{+0.04}$ \\
        \bottomrule
    \end{tabular}
\end{table}

\noindent\textbf{Task metrics.}
We estimate Pass@1 by averaging binary correctness over the eight sampled responses per problem and then over problems.
For Countdown, we estimate Best@8 by drawing 1,000 bootstrap samples per problem, each consisting of eight responses drawn with replacement from the original eight.
We take the maximum correctness in each resample and average over resamples and problems.
Math and Agentic RL use thinking mode. For Agentic RL, we average binary success over eight trajectories per task and then over tasks within each environment.
Sokoban uses disjoint training and evaluation seeds, which can produce identical levels.

\noindent\textbf{General-text perplexity.}
Our evaluation corpus draws on WikiText-103~\citep{merity2017wikitext}, FineWeb-Edu~\citep{lozhkov2024finewebedu}, C4~\citep{raffel2020c4}, PG-19~\citep{rae2020pg19}, arXiv and PubMed~\citep{cohan2018arxivpubmed}, CNN/DailyMail~\citep{see2017cnndm}, CodeParrot~\citep{tunstall2022codeparrot}, and non-math UltraChat~\citep{ding2023ultrachat}.
The 35B experiments use 80 documents per domain except WikiText-103, which yields 61 after filtering (701 total). The ablation uses 40 per domain (360 total).
We average token NLL within each document, average document means within each domain, and exponentiate the unweighted mean of the nine domain scores.
We compute $\Delta\mathrm{PPL}$ relative to each run's own step-0 perplexity using the logged NLL values.

\noindent\textbf{Temperature-calibrated perplexity ($\Delta\mathrm{PPL}^*$) and sharpening gap.}
Let $\mathcal{D}$ be the nine-domain general-text evaluation corpus and $z_\theta(s) \in \mathbb{R}^{|\mathcal{V}|}$ the pre-softmax logits of $\pi_\theta$ at prefix $s$. For a global scalar temperature $\tau > 0$, define the temperature-scaled policy $\pi_\theta^{(\tau)}(a \mid s) := \operatorname{softmax}(z_\theta(s)/\tau)_a$ and its corpus negative log-likelihood $\mathrm{NLL}(\pi_\theta^{(\tau)}) := -\frac{1}{|\mathcal{D}|}\sum_{(s,a)\in\mathcal{D}}\log\pi_\theta^{(\tau)}(a \mid s)$. We fit the optimal temperature $\tau^* := \arg\min_{\tau > 0}\mathrm{NLL}(\pi_\theta^{(\tau)})$ per checkpoint and define the calibrated perplexity $\mathrm{PPL}^*(\pi_\theta) := \exp(\mathrm{NLL}(\pi_\theta^{(\tau^*)}))$. The calibrated perplexity shift and sharpening gap in Figure~\ref{fig:forgetting_decomp} are then given by
\begin{align}
\Delta\mathrm{PPL}^*(\pi_\theta) := \mathrm{PPL}^*(\pi_\theta) - \mathrm{PPL}^*(\pi_0),
\qquad
\text{Sharpening gap}(\pi_\theta) := \mathrm{PPL}(\pi_\theta) - \mathrm{PPL}^*(\pi_\theta),
\end{align}
where $\mathrm{PPL}(\pi_\theta) := \exp(\mathrm{NLL}(\pi_\theta^{(1)}))$, $\Delta\mathrm{PPL}^*$ isolates genuine capability loss that cannot be undone by global logit rescaling, and the sharpening gap measures the remaining perplexity increase attributable to temperature sharpening. Their sum, $\mathrm{PPL}(\pi_\theta) - \mathrm{PPL}^*(\pi_0)$, is the value printed above each bar in Figure~\ref{fig:forgetting_decomp}. Both quantities use the corpus NLL pooled over all tokens of $\mathcal{D}$, on which $\tau^*$ is fitted, whereas $\Delta\mathrm{PPL}$ in the result tables averages the NLL within each domain and then across the nine domains, so the two are not directly comparable. The base model itself has $\tau^* = 1.06$ and a sharpening gap of $0.04$.

\section{Additional Results on Qwen3.5-2B}
\label{app:extra_exp}
\label{app:agentic_2b}

\begin{figure*}[htbp]
    \centering
    \includegraphics[width=1.0\linewidth]{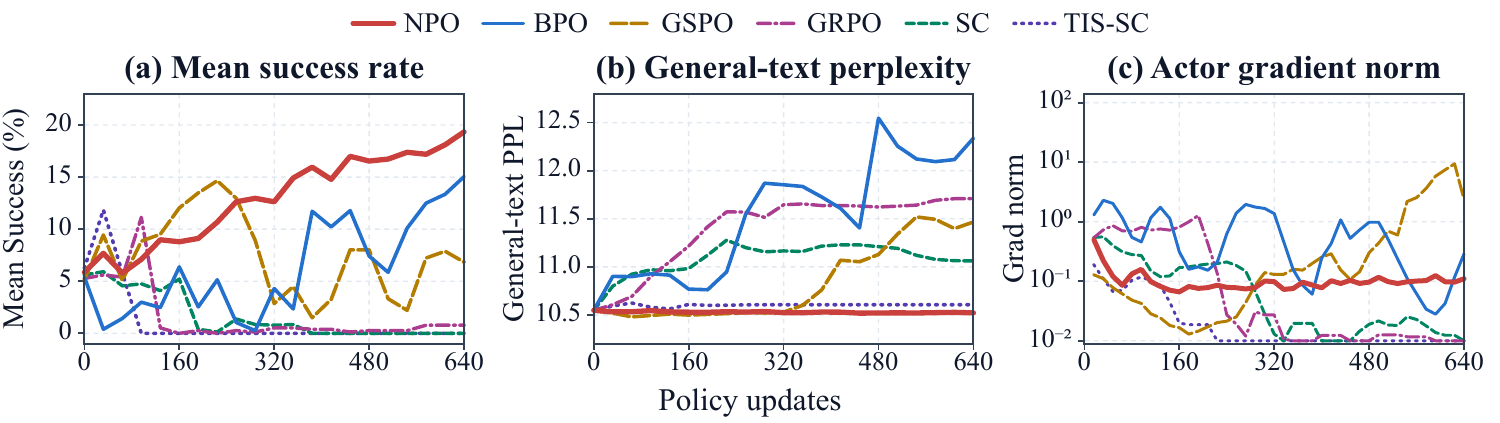}
    \caption{\textbf{Agentic RL training dynamics on Qwen3.5-2B.} \textbf{(a)} Mean success rate, \textbf{(b)} general-text perplexity, and \textbf{(c)} actor gradient norm versus policy updates.}
    \label{fig:5}
\end{figure*}

We further evaluate Qwen3.5-2B on multi-environment Agentic RL in non-thinking mode for $640$ updates (AdamW, learning rate $2\times10^{-6}$, W4A16 FP4 rollouts with group size 128, 8 A100 80GB GPUs for training and 8 for rollouts, mean lag $4.61$ versions; 128/128/256 validation episodes with step limits 50/15/15 on ALFWorld/Sokoban/WebShop).
As shown in Table~\ref{tab:agentic_main} and Figure~\ref{fig:5}, \Ours reaches $19.34\%$ mean success ($+4.30$ percentage points over BPO and $+4.69$ points over GSPO) while keeping $\Delta\mathrm{PPL} = -0.03$ versus $+1.79$ for BPO. Across training, \Ours maintains bounded actor gradient norms and improves steadily through the final update, whereas GRPO, SC, and TIS-SC collapse below $1\%$ success.

\begin{table}[htbp]
    \setlength{\tabcolsep}{6.0pt}
    \footnotesize
    \centering
    \caption{Agentic RL performance on Qwen3.5-2B.}
    \begin{tabular}{lccccc}
\toprule
\multirow{2}{*}{Algorithm} & \multicolumn{3}{c}{Success Rate (\%) $\uparrow$} & \multirow{2}{*}{Mean (\%) $\uparrow$} & \multirow{2}{*}{$\Delta\mathrm{PPL}$ $\downarrow$} \\
\cmidrule(lr){2-4}
 & ALFWorld & Sokoban & WebShop & & \\
\midrule
Base Model ($\pi_0$) & 2.41 & 5.99 & 8.37 & 5.59 & $0.00$ \\
\midrule
GRPO~\citep{shao2024deepseekmath} & 0.00 & 1.95 & 31.45 & 11.13 & $+0.35$ \\
GSPO~\citep{zheng2025gspo} & 6.64 & 8.20 & 29.10 & 14.65 & $\mathbf{-0.03}$ \\
SC~\citep{scorecentering2026} & 4.69 & 10.55 & 2.54 & 5.92 & $+0.25$ \\
TIS-SC~\citep{scorecentering2026} & \textbf{12.89} & \textbf{11.33} & 11.33 & 11.85 & $+0.05$ \\
BPO~\citep{bpo2026} & 5.86 & 6.64 & 32.62 & 15.04 & $+1.79$ \\
\midrule
\Ours\ (Ours) & 3.91 & \textbf{11.33} & \textbf{42.77} & \textbf{19.34} & $\mathbf{-0.03}$ \\
\bottomrule
\end{tabular}
    \label{tab:agentic_main}
\end{table}

\section{Extended Related Work}
\label{app:related_work}

\noindent\textbf{Policy-Gradient RL for LLM Reasoning.}
Building on PPO~\citep{schulman2017proximal}, critic-free policy-gradient methods have become the dominant paradigm for RL with verifiable rewards (RLVR), led by GRPO~\citep{shao2024deepseekmath,deepseekr1}, RLOO~\citep{rloo}, REINFORCE++~\citep{hu2025reinforcepp}, and GPG~\citep{chu2025gpg}.
Subsequent work has refined nearly every component of this pipeline: rollout filtering, length-bias removal, and optimal sequence- or token-level baselines~\citep{yu2025dapo,drgrpo,opo,zhang2025srpo,li2026otb}; advantage margin and normalization~\citep{xiong2025aapo,xiao2025bnpo}; replay-enhanced off-policy reuse~\citep{li2025repo}; entropy-driven exploration~\citep{8020rule,entropy_perspective,cui2025entropy_mechanism}; sequence- or geometric-mean ratio stabilization~\citep{zhao2025gmpo,zheng2025gspo,sapo2025,gvpo}; and large-scale RL compute scaling laws~\citep{khatri2025scaling}.
Multi-turn agentic RL further extends group-relative credit assignment across environment trajectories~\citep{feng2025gigpo}.
However, most of these methods assume near-on-policy rollouts and rely on clipped importance ratios $\pi_\theta/\mu$, which remain vulnerable when rollouts are simultaneously stale and quantized.

\noindent\textbf{Asynchronous RL and Training--Inference Mismatch.}
Modern RL systems decouple rollout generation from policy training to maximize throughput~\citep{espeholt2018impala,sheng2025hybridflow,fu2025areal,piche2025pipelinerl,hou2026single_rollout}.
In such systems, the behavior distribution $\mu$ diverges from the learner $\pi_\theta$ for two compounding reasons: \emph{policy staleness} (trajectories generated by older checkpoints, or even mixed checkpoints during partial rollouts) and \emph{training--inference mismatch} from low-precision quantization, kernel differences, or MoE routing divergence~\citep{yao2025mismatch,liu2025rlcollapse,liu2025flashrl,ma2025routing,khatri2025scaling}.
System-level approaches reduce the numerical discrepancy directly via higher-precision inference, low-precision FP8 training--rollout stacks, or router alignment~\citep{qi2025fp16,qiu2026fp8rl,xi2026jetrl,ma2025routing}, which are complementary to algorithmic stabilization and do not eliminate asynchronous staleness.

\noindent\textbf{Algorithmic Off-Policy Corrections, Divergence Regularization, and Policy Mirror Descent.}
Algorithmic defenses against off-policy mismatch fall into two main families.
The first modifies importance-weighted policy gradients or trust-region constraints---via truncated or masked importance sampling (TIS/MIS/IcePop)~\citep{ionides2008tis,yao2025mismatch,ling2025icepop}, clipped importance weights (CISPO)~\citep{minimax2025m1}, tapered off-policy REINFORCE (TOPR)~\citep{leroux2025topr}, adaptive layerwise perturbations~\citep{ye2026alp}, or non-uniform and divergence-based trust regions (DPPO, FIPO)~\citep{qi2026dppo,ma2026fipo,mao2026trustregion}---trading off variance and bias when $\pi_\theta/\mu$ is heavy-tailed.
Recent studies also highlight subtle gradient mismatches in sampled KL estimators and divergence regularizers~\citep{shah2025comedy,yao2026divergence}.
Score Centering (SC)~\citep{scorecentering2026} avoids importance ratios altogether by subtracting the behavior-policy expected score, optionally combined with TIS (TIS-SC), but provides no reference anchor to bound multi-step drift.
The second family derives regression objectives from Policy Mirror Descent (PMD)~\citep{tomar2022mdpo,lan2023policy} that eliminate the partition function---including DPO~\citep{rafailov2023dpo}, Trajectory Balance (TB)~\citep{malkin2022trajectory} and its asynchronous variant TBA~\citep{bartoldson2025tba}, BPO~\citep{bpo2026}, and VIMPO~\citep{kang2026vimpo}.
\Ours bridges these two lines: centering the PMD optimality condition under $\mu$ recovers an importance-ratio-free SC gradient paired with an analytical token-level variance regularizer.

\noindent\textbf{Reference Anchors and Catastrophic Forgetting in RL.}
Recent analyses show that while online RL forgets less than SFT, unconstrained policy updates still induce OOD capability degradation and entropy collapse~\citep{shenfeld2026razor,jin2026heals,luo2026rlforgets}.
Static anchoring to the base model $\pi_0$ preserves general capability at the cost of capping task performance, whereas moving-reference methods~\citep{gorbatovski2024trdpo,rame2024warp,zhang2026emapg} replace $\pi_0$ with an exponential moving average of past policies.
Inspired by Nesterov lookahead~\citep{nesterov1983method} and Polyak averaging~\citep{polyak1992acceleration}, \Ours generalizes moving anchors via $\phi_k = \alpha\theta_k + (1-\alpha)m_k$, decoupling long-horizon memory ($\beta$) from pullback proximity ($\alpha$).

\end{document}